\documentclass[journal]{IEEEtran}
\usepackage{pgfplots}
\usepackage{subcaption}

\usepackage{amssymb}
\usepackage{algorithm}
\usepackage{algpseudocode}
\usepackage{color}
\usepackage{epsf}
\usepackage{psfrag}
\usepackage{epsfig}
\usepackage{graphicx}
\usepackage{amsfonts}
\usepackage{textcomp}
\usepackage{comment}
\usepackage{footnote}
\usepackage{tablefootnote}
\usepackage[flushleft]{threeparttable}
\usepackage{paralist}
\usepackage{mdwlist}
\usepackage{amssymb}
\usepackage{amsmath}
\usepackage{url}
\usepackage{verbatim}
\usepackage{alltt}
\usepackage{balance}
\usepackage{multirow}
\usepackage{epstopdf}
\usepackage{textcomp}
\usepackage{bbm}
\usepackage{lipsum}% http://ctan.org/pkg/lipsum
\usepackage{float}
\usepackage{booktabs}
\usepackage{slashbox}
\usepackage[table]{xcolor}
\usepackage{array}
\usepackage{boldline}
\usepackage{caption,setspace}
\usepackage{mathtools}
\usepackage{adjustbox}
\usepackage{upgreek}
\usepackage{ stmaryrd }

\usepackage{calligra}
\usepackage[T1]{fontenc}
\usepackage{ upgreek }
\usepackage{ mathrsfs }
\usepackage{ upgreek }

\usepackage{microtype}
\usepackage{lineno}

\usetikzlibrary{arrows.meta,positioning}

\usepackage{amsmath,amsfonts,amssymb}
\usepackage{booktabs}

\usepackage[algo2e,ruled,vlined,linesnumbered]{algorithm2e}

\definecolor{green1}{RGB}{0,175,0}
\definecolor{blue1}{RGB}{0,150,200}
\definecolor{green2}{RGB}{202,255,202}
\definecolor{red2}{RGB}{0,150,200}

\usepackage[colorlinks=true, linkcolor=black, citecolor=black, urlcolor=blue]{hyperref}

\usepackage[normalem]{ulem}
\usepackage{cancel}
\usepackage{svg}

\usepackage{cite}
\usepackage{amsmath}
\usepackage{graphicx}

\usepackage{times}
\usepackage{latexsym}

\usepackage[T1]{fontenc}
\usepackage[utf8]{inputenc}

\usepackage{microtype}

\usepackage{inconsolata}

\usepackage{graphicx}
\usepackage{adjustbox}
\usepackage{multirow}
\usepackage{amsmath}
\usepackage{amsfonts}
\usepackage{xcolor}
\usepackage{mathrsfs}

\usepackage{xcolor}
\usepackage{pifont}
\usepackage{subcaption}
\pgfplotsset{compat=1.18}

\usepackage{algorithm}
\usepackage{algpseudocode}

\usepackage{array}
\ifCLASSINFOpdf
\else
\fi
\begin{document}

% \title{Blurb-Refined Inference from Crowdsourced Book Reviews using Hierarchical Genre Mining with Dual-Path Graph Convolutions}

% \title{Hierarchical Book Organization for Learning-Resource Discovery using Dual-Path Graph Convolutions}

% \title{Hierarchical Book Content Organization for Consumer-Facing Digital Reading Platforms Using Dual-Path Graph Convolutions}

% \title{Generative and Discriminative Vision-Language Approaches to Scientific Figure Panel Classification}

\title{IIT Patna at ``ICPR 2026 Competition on Beyond Visible Spectrum: AI for Agriculture 2026''}

\author{Soumyajyoti Mohanta,
Sasmit Shashwat,
Shresth Kasyap,
Ayush Bansal,
Tejas Tanmay Singh,
Abhay V. Hegde,
Saba Akram, 
Kumari Priya,
Utsav Kumar Nareti, 
Bibek Das, 
Chandranath Adak \\
Dept. of CSE, Indian Institute of Technology Patna, India-801106\\
{ \{soumyajyoti\_2301ai23, saba\_2422cs15, priya\_2321cs02\}@iitp.ac.in}}

\maketitle

\begin{abstract}
The competition \href{https://www.kaggle.com/competitions/beyond-visible-spectrum-ai-for-agriculture-2026/overview}
{\textcolor{black}{``Beyond Visible Spectrum: AI for Agriculture 2026''}} focused on leveraging multimodal and multispectral remote sensing data for automated crop disease recognition. We participated in both competition tasks with three independent solution frameworks, two for Task 1 and one for Task 2. Task 1, ``Automated Multimodal Crop Disease Diagnosis from Multimodal Remote Sensing Imagery,'' involved crop disease recognition from co-registered RGB, multispectral, and hyperspectral UAV imagery. Two of our submitted solutions, represented by the teams \textbf{21XA Soumyajyoti Mohanta} and \textbf{IITP\_CV\_1}, achieved 1st and 3rd positions, respectively, on the final Task 1 leaderboard. These solutions explored complementary strategies, including temperature-calibrated multimodal ensemble fusion with physical modeling and optimal transport, and multimodal deep representation learning with hard-voting ensembles. Task 2, ``Boosting Automatic Crop Diseases Classification Using Sentinel Satellite Data and Self-Supervised Learning,'' addressed crop disease classification from multispectral Sentinel satellite imagery. Our third solution, submitted by \textbf{IITP CV TEAM 9}, employed a hierarchical classification framework based on a pretrained Swin Transformer, combining a parent classifier with specialized child classifiers to address fine-grained class confusion, and achieved 10th position on the final Task 2 leaderboard. This report provides a concise overview of the three approaches, their underlying methodologies, and their competition results, highlighting the effectiveness of multimodal fusion, spectral representation learning, ensemble methods, and hierarchical classification for agricultural disease recognition.
\end{abstract}


\section{Introduction}
\label{sec:intro}

Crop diseases are a major threat to agricultural productivity and food security, making timely and reliable disease detection an important component of precision agriculture. Conventional monitoring relies largely on manual inspection or visible-spectrum imagery, which can be difficult to scale and may not capture physiological changes before visible symptoms appear. Remote sensing provides a scalable alternative, while multispectral and hyperspectral imagery offer spectral information beyond RGB observations that can reveal subtle changes associated with plant stress and disease \cite{mahlein2013development,singh2016disease,singh2011emergence}.

However, effective crop disease recognition from remote sensing data remains challenging. Multispectral and hyperspectral imagery are high-dimensional and provide complementary information that requires appropriate feature representation and fusion. RGB imagery can provide useful visual and spatial cues, but combining these heterogeneous modalities is non-trivial. The problem is further complicated by limited labeled samples, class imbalance, similarity between disease categories, and distribution shifts caused by different acquisition conditions. These challenges motivate methods that can combine complementary spectral and visual information while improving robustness and discrimination.

% To address these challenges, three complementary solution frameworks were developed for the
% \href{https://www.kaggle.com/competitions/beyond-visible-spectrum-ai-for-agriculture-2026/overview}
% {\textcolor{blue}{``Beyond Visible Spectrum: AI for Agriculture 2026''}}
% competition, comprising two solutions for Task~1 and one solution for Task~2. The Task~1 solutions explore temperature-calibrated ensemble fusion with domain adaptation and multimodal deep representation learning with hard voting. The Task~2 solution employs a hierarchical transformer-based framework with pretrained spectral--spatial representations and specialized classifiers for fine-grained disease discrimination. These solutions achieved 1st and 3rd positions in Task~1 and 10th position in Task~2. This report provides a concise overview of the three approaches, their key methodological ideas, and their competition results.

To address these challenges, the
\href{https://www.kaggle.com/competitions/beyond-visible-spectrum-ai-for-agriculture-2026/overview}{\textcolor{black}{``Beyond Visible Spectrum: AI for Agriculture 2026''}}
competition \cite{han2024icpr} featured two tracks: Task~1 focuses on multimodal crop disease diagnosis from co-registered RGB, multispectral, and hyperspectral UAV imagery, while Task~2 targets crop disease classification from multispectral Sentinel-2 satellite imagery with self-supervised learning. We developed three complementary solution frameworks across these tracks, comprising two solutions for Task~1 and one solution for Task~2. The Task~1 solutions explore temperature-calibrated ensemble fusion with domain adaptation and multimodal deep representation learning with hard voting. The Task~2 solution employs a hierarchical transformer-based framework with pretrained spectral--spatial representations and specialized classifiers for fine-grained disease discrimination. These solutions achieved 1st and 3rd positions in Task~1 and 10th position in Task~2. This report provides a concise overview of the three approaches, their key methodological ideas, and their competition results.

% \begin{figure}[t]
% \centering
% \includegraphics[width=0.48\textwidth]{figs/task1_leaderboard.pdf}
% \includegraphics[width=0.48\textwidth]{figs/task2_leaderboard.pdf}
% \caption{Competition leaderboards. Left: Task~1
% (\emph{Automated Multimodal Crop Disease Diagnosis from Multimodal Remote Sensing Imagery}). Right: Task~2 (\emph{Boosting Automatic Crop Diseases Classification Using Sentinel Satellite Data and Self-Supervised Learning}). The four submitted frameworks are highlighted.}
% \label{fig:leaderboard}
% \end{figure}

\section{Proposed Methodologies}
\label{sec:methodology}

The three solutions employ complementary strategies for crop disease recognition from remote sensing imagery. The Task~1 approaches focus on multimodal UAV data, combining spectral feature engineering, deep representation learning, domain adaptation, and ensemble fusion. The Task~2 approach employs pretrained transformer representations and hierarchical classification to distinguish between spectrally similar disease categories.

\begin{figure}[t]
  \centering
  \includegraphics[width=0.49\textwidth]{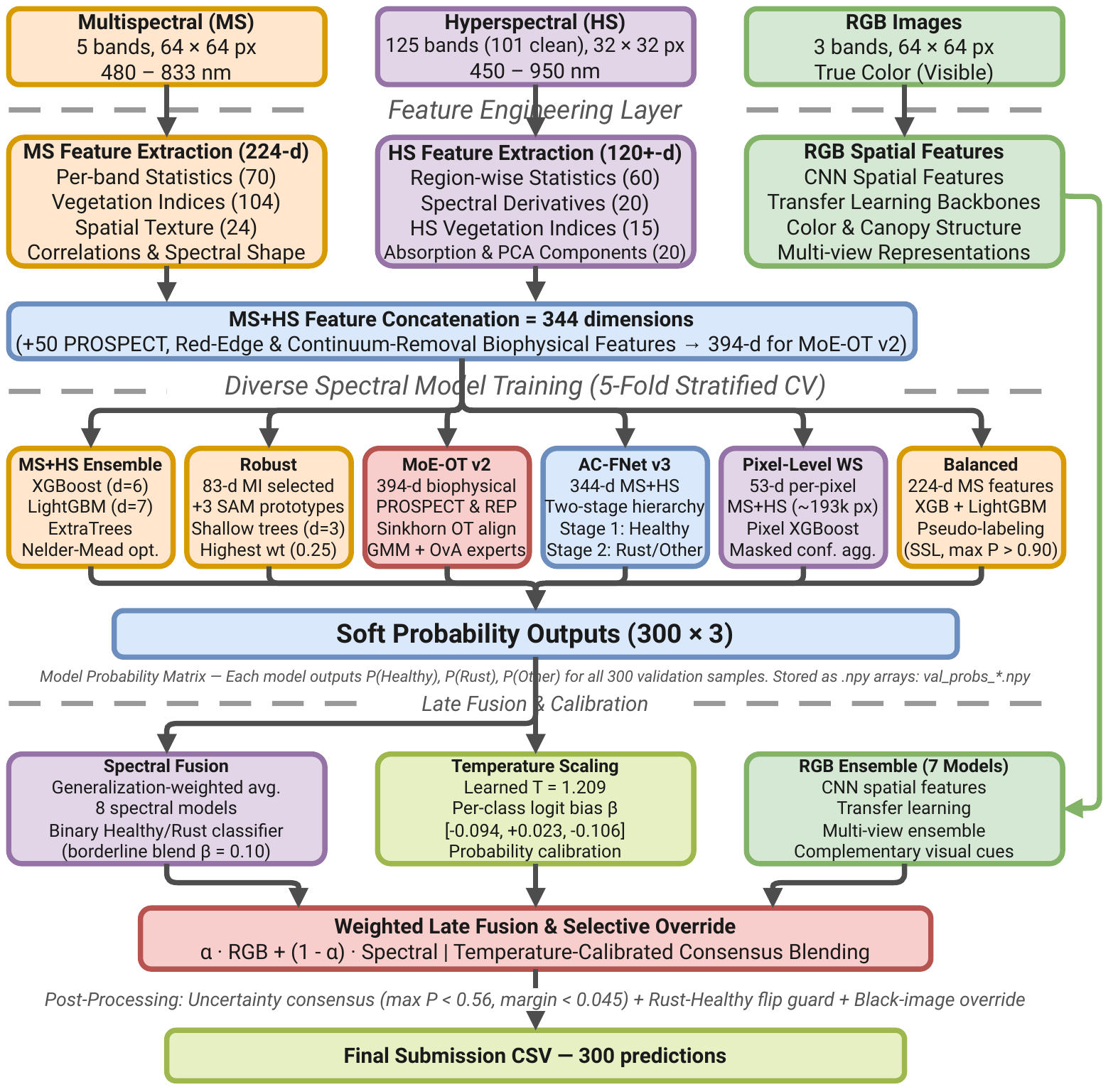}
  % \caption{System architecture overview. The pipeline processes three imaging modalities through domain-specific feature engineering, trains diverse models with different inductive biases, and fuses predictions through temperature-calibrated late fusion. Orange: MS pathway, purple: HS pathway, green: RGB pathway, pink: novel MoE-OT contributions.}
  % \caption{System architecture showing domain-specific feature engineering and diverse models for three modalities, with temperature-calibrated late fusion.}
  \caption{Workflow of Framework 1.}
  \label{fig:framework1_arch}
\end{figure}

\subsection{Framework 1: Feature Engineering and Calibrated Ensemble Fusion (Team: 21XA Soumyajyoti Mohanta)}

Figure~\ref{fig:framework1_arch} presents the overall architecture of the first framework, which combines domain-informed spectral feature engineering, diverse model architectures, and calibrated late fusion for wheat disease classification. Multispectral (MS; 5 bands, $64\times64$) and hyperspectral (HS; 101 clean bands, $32\times32$) patches pass through dedicated pipelines to extract 224 MS features (per-band statistics, vegetation indices, correlations, texture, and spectral shape) and over 120 HS features (regional statistics, spectral derivatives, narrow-band indices, absorption depths, and 20 PCA components), which concatenate into a 344-dimensional MS+HS vector. Additional leaf-optics features~\cite{jacquemoud1990prospect,rouse1974monitoring}---Gaussian-fitted red-edge position estimates, simplified PROSPECT chlorophyll proxies, and continuum-removed reflectance spectra computed via Andrew's monotone chain algorithm~\cite{andrew1979another}---expand this space to 394 dimensions exclusively for the Mixture-of-Experts with Optimal Transport (MoE-OT v2) model, while RGB patches ($64\times64\times3$) follow a separate CNN transfer-learning pathway.

Across these feature spaces, the framework trains an eight-model spectral portfolio alongside a 7-model RGB ensemble: three tree-based models (XGBoost, LightGBM, and ExtraTrees) and AC-FNet v3 (a two-stage hierarchical classifier isolating Healthy before separating Rust from Other) operate on the 344-dimensional MS+HS vector; a feature-selected Robust model uses 83 mutual-information-selected features plus Spectral Angle Mapper (SAM) distances with shallow regularized trees ($d=3$); a Balanced model uses 224-dimensional MS features with semi-supervised pseudo-labeling; a Pixel-Level Weak Supervision (Pixel WS) model expands 577 training patches into $\sim$193,000 per-pixel samples (53-d MS+HS); and MoE-OT v2 applies Sinkhorn Optimal Transport~\cite{courty2016optimal,cuturi2013sinkhorn} over the 394-dimensional biophysical space. Each spectral model outputs $300\times3$ soft probabilities combined via generalization-weighted late fusion, refined with a binary Healthy/Rust classifier on borderline cases, blended with the RGB ensemble, and post-processed via temperature scaling ($T=1.209$), per-class logit bias, uncertainty-based consensus blending, and deterministic corrupted-image overrides.

% Update end

\subsection{Framework 2: Multimodal Representation Learning and Hard-Voting Ensemble (Team: IITP\_CV\_1)}

% Figure~\ref{fig:framework2_arch} illustrates the architecture of the second framework, which combines deep visual representations, spectral feature engineering, and expert-based classification through three parallel pipelines operating on co-registered RGB, multispectral (MS), and hyperspectral (HS) inputs. The first pipeline extracts deep representations using pretrained ConvNeXt V2 models and a Spectral--Spatial Feature Tokenization Transformer (SSFTT) \cite{woo2023convnext,sun2022spectral}. The resulting embeddings are concatenated and classified using CatBoost \cite{prokhorenkova2018catboost}. The second pipeline employs spectral feature engineering, Optimal Transport-based domain alignment with Sinkhorn regularization \cite{courty2017optimal,cuturi2013sinkhorn}, and a spectral mixture-of-experts model with density-based routing. The third pipeline extracts engineered spectral features and employs XGBoost \cite{chen2016xgboost} and LightGBM \cite{ke2017lightgbm} classifiers with stratified cross-validation and soft-voting aggregation.

% The predictions of the three complementary pipelines, denoted by $y_A$, $y_B$, and $y_C$, are combined through majority hard voting to determine the final classification among Healthy, Rust, and Other.

% Updated Start

\begin{figure}[!t]
  \centering
  \includegraphics[width=0.49\textwidth,height=0.9\linewidth]{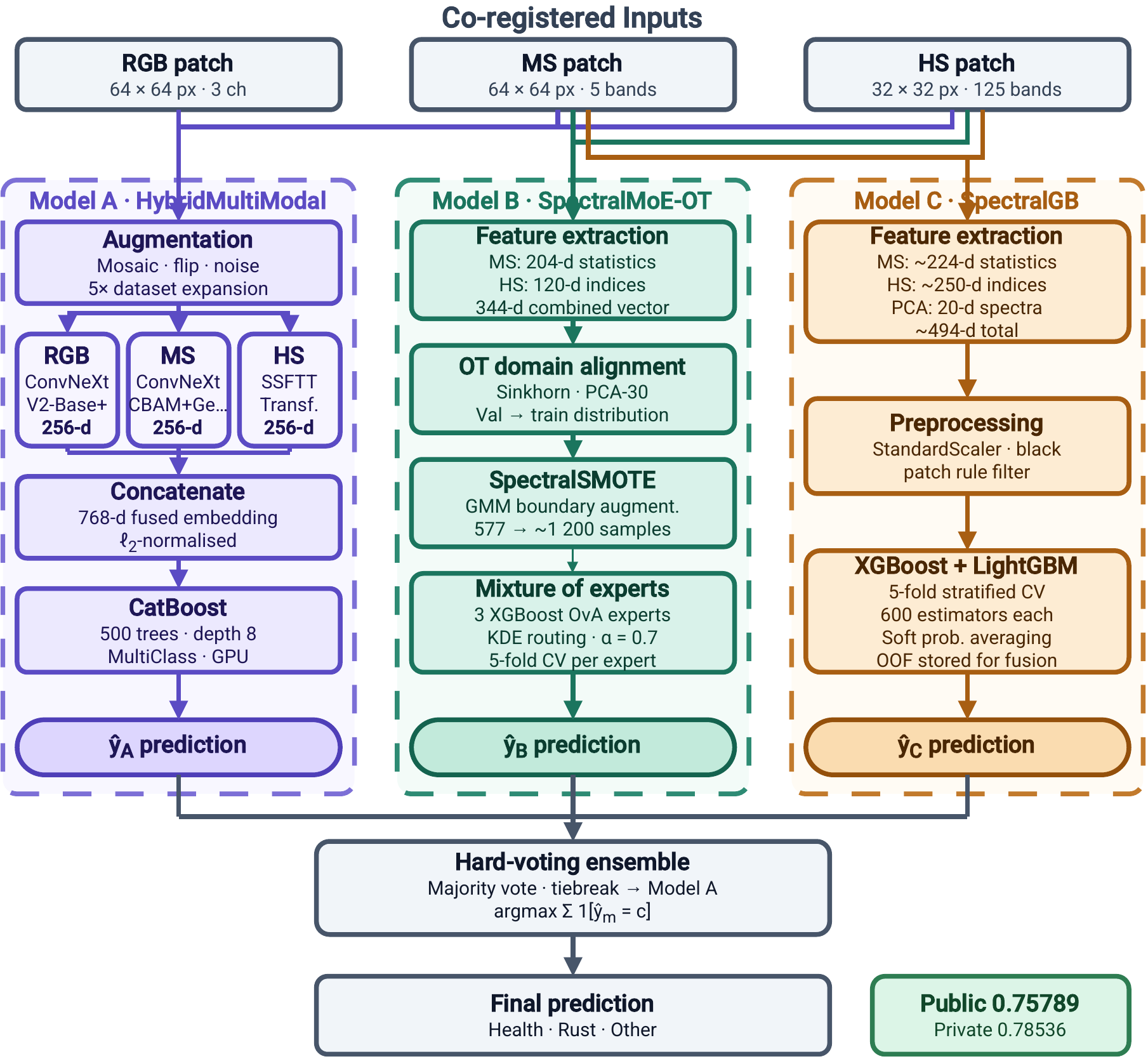}
  \caption{Workflow of Framework 2.}
  % \caption{Framework~2 hard-voting ensemble. Co-registered RGB, multispectral (MS), and hyperspectral (HS) patches enter three parallel pipelines: Model~A combines ConvNeXt V2 and SSFTT representations with CatBoost; Model~B (SpectralMoE-OT) uses Optimal Transport-based domain alignment and density-based mixture-of-experts classification; and Model~C (SpectralGB) applies XGBoost and LightGBM to engineered spectral features. Their class predictions are combined by majority hard voting for final disease classification.}
  \label{fig:framework2_arch}
\end{figure}

Figure~\ref{fig:framework2_arch} illustrates the architecture of the second framework, which combines deep visual representations, spectral feature engineering, and expert-based classification through three parallel pipelines operating on co-registered RGB, multispectral (MS), and hyperspectral (HS) inputs. The first pipeline (Model~A, HybridMultiModal) applies spatially synchronized geometric and mosaic augmentations ($5\times$ expansion) before extracting 256-d $\ell_2$-normalized embeddings using pretrained ConvNeXt~V2-Base backbones for RGB and MS (with Spectral SE, CBAM, and GeM pooling) and a Spectral--Spatial Feature Tokenization Transformer (SSFTT) for HS~\cite{woo2023convnext,sun2022spectral}; the concatenated 768-d embeddings are classified via CatBoost~\cite{prokhorenkova2018catboost}. The second pipeline (Model~B, SpectralMoE-OT) constructs a 344-d MS+HS feature vector, applies Sinkhorn Optimal Transport alignment in a 30-d PCA subspace~\cite{courty2016optimal,cuturi2013sinkhorn}, expands the training set from 577 to $\sim$1,200 samples via GMM-based boundary augmentation (SpectralSMOTE), and routes three One-vs-All XGBoost experts using KDE log-density weights ($\alpha=0.7$). The third pipeline (Model~C, SpectralGB) extracts $\sim$494 handcrafted MS, HS, and 20-d spectral PCA features and trains 5-fold stratified XGBoost~\cite{chen2016xgboost} and LightGBM~\cite{ke2017lightgbm} ensembles with soft-probability averaging and a deterministic black-patch filter.

% Updated end

The integer class predictions of the three complementary pipelines, denoted by $\hat{y}_A$, $\hat{y}_B$, and $\hat{y}_C$, are combined via majority hard voting to predict Healthy, Rust, or Other, with three-way disagreements broken in favor of Model~A.

\subsection{Framework 3: Hierarchical Transformer-Based Satellite Classification (Team: IITP CV TEAM 9)}

% The third framework addresses Task~2 using multispectral Sentinel satellite imagery to classify four disease categories: RPH, Blast, Rust, and Aphid. Selected spectral bands are resampled to a common spatial resolution and processed using a pretrained Swin-v2-Base model \cite{liu2021swin} to extract spectral--spatial representations, which are then supplied to a parent classifier and two specialized child classifiers. Figure~\ref{fig:framework4_arch} illustrates the hierarchical classification architecture. The parent classifier predicts the four classes, while the child classifiers independently distinguish between RPH and Blast, and between Rust and Aphid. The parent prediction determines the relevant class group, directing the decision toward the corresponding child classifier. As illustrated in the diagram, the parent outputs and the relevant child classifier outputs are combined to construct a final prediction vector, with the selected class group determining which pair of classes remains active. A learnable linear fusion layer combines the relevant parent and child logits to produce the final classification. The Swin-v2-Base feature extractor remains frozen during downstream classifier training to reduce overfitting when labeled training data are limited.

% update start
The third framework addresses Task~2 using multispectral Sentinel-2 satellite imagery to classify four crop disease categories: RPH, Blast, Rust, and Aphid. Because the raw dataset exhibits severe class imbalance (ranging from 475 RPH samples down to only 40 Rust samples), training samples are capped at a maximum of 200 per class, and an unbiased validation set is constructed with 20 samples per class (80 total). From the 12 raw Sentinel-2 bands captured at 10\,m, 20\,m, and 60\,m resolutions, all bands are bilinearly resampled to a common spatial grid, and 9 channels---visible (B2--B4), red-edge (B5--B7), NIR (B8), and SWIR (B11, B12)---are selected to match a Swin-v2-Base multispectral encoder pretrained on Satlas~\cite{liu2021swin,bastani2023satlaspretrain}. Although self-supervised contrastive learning and pseudo-labeling were explored on the competition's unlabeled data, they yielded lower fine-grained validation accuracy (38.00\%--65.00\%) under computational constraints and were excluded from the final pipeline.

\begin{figure}[t]
\centering
\includegraphics[width=0.98\linewidth]{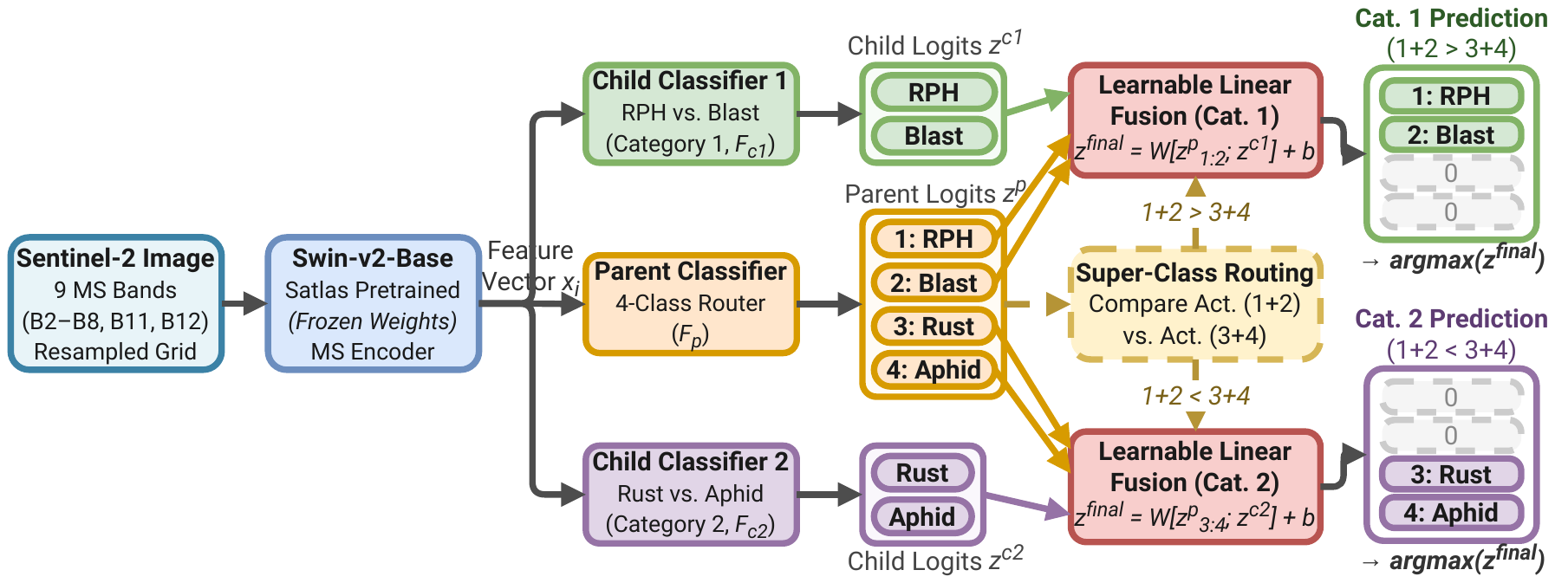}
\caption{Workflow of Framework 3.}
% \caption{Architecture of the Task~2 hierarchical classification framework. A multispectral satellite image is processed by a pretrained Swin-v2-Base feature extractor to obtain a feature vector. The parent classifier predicts the disease class, while the corresponding child classifier distinguishes between the relevant disease pair (RPH vs.\ Blast or Rust vs.\ Aphid). The parent and child outputs are combined to generate the final prediction vector and determine the disease class.}
\label{fig:framework4_arch}
\end{figure}

To avoid overfitting under data scarcity, the pretrained Swin-v2-Base backbone remains frozen during downstream training. As illustrated in Figure~\ref{fig:framework4_arch}, its extracted feature vector feeds a hierarchical ensemble comprising a four-class parent classifier and two specialized binary child classifiers: RPH vs.\ Blast (Category~1) and Rust vs.\ Aphid (Category~2). At inference, the parent classifier routes each sample to the higher-probability super-class, and a learnable linear fusion layer combines the corresponding two parent logits with the activated child logits to produce the final prediction.
% update end

\section{Experiments}
\label{sec:exp}
% \subsection{Experimental Setup and Evaluation Metrics}

% The three frameworks were developed and evaluated for the two tasks of the ``Beyond Visible Spectrum: AI for Agriculture 2026'' competition. The two Task~1 frameworks used multimodal UAV imagery, including RGB, multispectral, and hyperspectral observations, whereas the Task~2 framework used multispectral Sentinel satellite imagery. Each framework followed its corresponding task-specific data preprocessing and model-training pipeline.

The three frameworks were developed and evaluated across both tracks of the ``Beyond Visible Spectrum: AI for Agriculture 2026'' competition using the official evaluation protocols and classification accuracy metrics.

For Task~1, models were trained on co-registered UAV imagery comprising 600 training patches (577 usable MS/HS patches after excluding 23 zero-valued corrupted samples: 191 Healthy, 200 Rust, and 186 Other; 0 corrupted in RGB) and 300 evaluation patches (11 corrupted in MS/HS) spanning RGB ($64\times64\times3$), MS ($64\times64\times5$, 480--833\,nm), and HS ($32\times32\times125$, 450--950\,nm; 100--101 clean bands retained for handcrafted spectral pipelines and all 125 bands for deep HS tokenization). Training and evaluation sets were acquired on different dates (May~3 vs.\ May~8), introducing systematic temporal distribution shift. Both Task~1 frameworks employed 5-fold stratified cross-validation for spectral model development (with seed~42 in Framework~1 and Framework~2's SpectralGB, while Framework~2's deep CatBoost stage used an 80/20 split) alongside rule-based ``Other'' assignment for black patches (applied globally in Framework~1 and within SpectralGB in Framework~2), combining heterogeneous predictions via temperature-calibrated weighted late fusion (Framework~1) and majority hard voting (Framework~2).

For Task~2, Framework~3 evaluated Sentinel-2 multispectral satellite imagery (12 bands resampled from 10\,m/20\,m/60\,m to a common grid, with 9 channels selected) across four imbalanced classes (RPH: 475, Rust: 40). Training data were capped at 200 samples per class with a balanced 80-sample validation set (20 per class), comparing self-supervised baselines against frozen Satlas-pretrained Swin-v2-Base classifiers and the proposed parent--child hierarchical ensemble. On the final competition leaderboards, the two Task~1 submissions achieved 1st and 3rd positions, while the Task~2 submission achieved 10th position.

% The experiments investigated complementary approaches to crop disease recognition, including biophysical feature engineering, spectral representation learning, deep visual feature extraction, ensemble fusion, and hierarchical classification. For Task~1, the two frameworks combined modality-specific predictions using calibrated probability fusion and hard voting. For Task~2, the hierarchical framework combined predictions from a parent classifier and specialized child classifiers to improve discrimination among fine-grained disease categories.

% Performance was assessed using the evaluation protocol and metrics specified by the competition organizers. The final results are reported in terms of the official leaderboard positions, with the two Task~1 submissions achieving 1st, and 3rd, positions and the Task~2 submission achieving 10th position. 

\section{Results and Discussions}
\label{subsec:results}

% \noindent\textbf{Framework 1 (Task 1).}
% Table~\ref{tab:models} summarizes the model portfolio for the biophysically informed ensemble, which produces $300\times3$ probability matrices per model that are combined through calibrated late fusion. Replacing end-to-end deep learning with domain-informed feature engineering raised the public score from 0.53120 for a raw multispectral CNN baseline to 0.70240 for a 344-dimensional gradient-boosted baseline, and the final eight-model calibrated fusion is the system submitted to the leaderboard. The eight constituent models receive fusion weights that reflect generalization rather than in-sample accuracy, with the highest weight (0.25) assigned to the shallow, feature-selected model that exhibited the smallest cross-validation-to-leaderboard gap. We note that the source report identifies its pseudo-labeling component as a form of indirect information leakage through the validation set, which may inflate the reported performance estimate.

\subsection{Framework 1 (Task 1)}
Table~\ref{tab:models} summarizes the model portfolio for the biophysically informed ensemble, in which each spectral model produces a $300\times3$ probability matrix combined through calibrated late fusion alongside the RGB ensemble. Replacing end-to-end deep learning with domain-informed feature engineering raised 5-fold stratified cross-validation accuracy from approximately 53\% for a 7-channel multispectral CNN baseline (with SE blocks and focal loss) to approximately 70\% for XGBoost trained on handcrafted features, with the 344-dimensional MS+HS feature set providing the best bias--variance tradeoff over smaller (83-dim) and larger (470-dim) feature sets; the full calibrated multi-modal fusion achieved a final score of 0.80000 (1st place) on the Task~1 leaderboard. The eight spectral models receive fusion weights that reflect generalization rather than in-sample accuracy, with the highest weight (0.25) assigned to the shallow, feature-selected model that exhibited the smallest cross-validation-to-leaderboard gap. Finally, we note that the semi-supervised pseudo-labeling component utilizes high-confidence validation predictions, constituting a form of indirect information leakage that may inflate validation estimates.

% \begin{table}[t]
% \centering
% \caption{Model portfolio. Each model produces $300\times3$ probability matrices. Fusion weights are shown in the rightmost column.}
% \label{tab:models}
% \begin{adjustbox}{width=\linewidth}
% \begin{tabular}{@{}p{2.8cm}p{2.5cm}p{3.2cm}c@{}}
% \toprule
% \textbf{Model} & \textbf{Features} & \textbf{Key Technique} & \textbf{Weight} \\
% \midrule
% MS+HS XGBoost    & 344-dim MS+HS    & Gradient boosting (d=6)     & 0.15 \\
% MS+HS LightGBM   & 344-dim MS+HS    & Leaf-wise boosting (d=7)    & 0.15 \\
% MS+HS ExtraTrees  & 344-dim MS+HS    & Random split selection      & 0.10* \\
% Robust            & 83-dim selected  & Feature selection + shallow  & \textbf{0.25} \\
% Balanced          & 224-dim MS       & Pseudo-labeling (SSL)       & 0.15 \\
% Pixel WS          & 53-dim per-pixel & Weak label expansion        & 0.10 \\
% MoE-OT v2        & 394-dim + biophys & OT alignment + experts      & 0.15 \\
% AC-FNet v3        & 344-dim MS+HS    & Two-stage Healthy isolation  & 0.01 \\
% \bottomrule
% \multicolumn{4}{l}{\footnotesize *Via Nelder-Mead optimized internal ensemble (XGB:0.32, LGB:0.07, ET:0.61)}
% \end{tabular}
% \end{adjustbox}
% \end{table}

\begin{table}[b]
\centering
\caption{Model portfolio for Framework 1 (Task 1). Each spectral model produces a $300\times3$ soft probability matrix combined via normalized weighted fusion ($\sum w_i = 1.06$), followed by late fusion with the RGB ensemble.}
\label{tab:models}
\begin{adjustbox}{width=\linewidth}
% \renewcommand{\arraystretch}{1.12}
% \begin{tabular}{@{}p{2.8cm}p{2.5cm}p{3.2cm}c@{}}
\begin{tabular}{@{}lllc@{}}
\toprule
\textbf{Model} & \textbf{Features} & \textbf{Key Technique} & \textbf{Weight} \\
\midrule
MS+HS XGBoost    & 344-dim MS+HS        & Gradient boosting ($d=6$)       & 0.15 \\
MS+HS LightGBM   & 344-dim MS+HS        & Leaf-wise boosting ($d=7$)      & 0.15 \\
MS+HS ExtraTrees & 344-dim MS+HS        & Random split selection          & 0.10\textsuperscript{*} \\
Robust           & 83-dim selected      & MI selection + shallow ($d=3$)  & \textbf{0.25} \\
Balanced         & 224-dim MS           & Pseudo-labeling (SSL)           & 0.15 \\
Pixel WS         & 53-dim per-pixel     & Weak label expansion            & 0.10 \\
MoE-OT v2        & 394-dim (biophys.)   & OT alignment + OvA experts      & 0.15 \\
AC-FNet v3       & 344-dim MS+HS        & Two-stage Healthy isolation     & 0.01 \\
\midrule
RGB Ensemble     & RGB ($64\times64\times3$) & 7-model CNN + transfer learning & $\alpha$\textsuperscript{$\dagger$} \\
\bottomrule
\end{tabular}
\end{adjustbox}
\vspace{2pt}
\parbox{\linewidth}{\raggedright\scriptsize
\textsuperscript{*}Internal MS+HS ensemble weights optimized via Nelder--Mead (XGB: 0.32, LGB: 0.07, ET: 0.61); spectral fusion weights are normalized by $\sum w_i = 1.06$.\\
\textsuperscript{$\dagger$}Blended with the spectral ensemble at late fusion ($\alpha\cdot\text{RGB} + (1-\alpha)\cdot\text{Spectral}$) with confidence-gated selective override.}
\end{table}

\subsection{Framework 2 (Task 1)} Table~\ref{tab:results_f2} reports the subsystem and ensemble scores. Model B (SpectralMoE-OT) is the strongest individual member (public 0.75789), while the hard-voting ensemble matches it on the public set and improves to 0.78536 on the private set. The three subsystems were designed to fail differently: HybridMultiModal relies on pretrained deep representations but is sensitive to raw-pixel domain shift; SpectralMoE-OT explicitly corrects the temporal shift via Optimal Transport on engineered spectral features but may miss fine spatial texture; SpectralGB is computationally cheap and robust across a ~494-d feature space but does not capture cross-modal spatial–spectral interactions. The positive public-to-private gap of the ensemble is consistent with the domain-adaptation component contributing complementary generalization.

\begin{table}[t]
\centering
\caption{Contribution of individual subsystems in Framework~2 (Task~1).}
\label{tab:results_f2}
\begin{adjustbox}{width=\linewidth}
\begin{tabular}{lcccc}
\toprule
Configuration & Modalities & Features & Public & Private \\
\midrule
Model A (HybridMultiModal) & RGB+MS+HS & 768-d deep embed. & 0.69473 & -- \\
Model B (SpectralMoE-OT) & MS+HS & 344-d spectral & 0.75789 & -- \\
Model C (SpectralGB) & MS+HS & $\sim$494-d MS+HS+PCA & 0.68421 & -- \\
\textbf{A + B + C (hard voting)} & RGB+MS+HS & mixed & \textbf{0.75789} & \textbf{0.78536} \\
\bottomrule
\end{tabular}
\end{adjustbox}
\end{table}

\subsection{Framework 3 (Task 2)}
Table~\ref{tab:results_f4} compares the hierarchical ensemble against the strongest single-model baseline. Across ablations, self-supervised approaches (masked autoencoding, contrastive pretraining, and pseudo-labeling) achieved 72.50\%--87.50\% coarse accuracy but struggled on four-class fine-grained validation accuracy (38.00\%--65.00\%), whereas freezing the Satlas-pretrained Swin-v2-Base backbone with a supervised CNN/FC head reached 97.50\% coarse accuracy and 75.00\% fine-grained validation accuracy. Introducing the parent--child hierarchical ensemble preserves 97.50\% coarse discrimination while raising four-class validation accuracy by 17.5 percentage points to 92.50\%, confirming that specialized child classifiers resolve intra-group RPH/Blast and Rust/Aphid confusion on the validation split. On the official test set, however, accuracy drops by 17.5 percentage points from 92.50\% to 75.00\% (10th place). This generalization gap likely reflects the small size of the balanced validation set (20 samples per class, 80 total), limited minority-class training support (40 Rust samples), and distribution shift between validation and test acquisitions under a frozen backbone. Because test-set accuracy was not evaluated for the standalone baseline, the net test-time gain of the hierarchical head over the flat baseline cannot be directly quantified, underscoring the need for end-to-end adaptation and stronger regularization in future work.

\begin{table}[t]
\centering
\caption{Reported results for Framework~3 (Task~2). Coarse accuracy measures super-class discrimination; validation and test accuracy are four-class metrics.}
\label{tab:results_f4}
\begin{adjustbox}{width=\linewidth}
\begin{tabular}{lccc}
\toprule
\textbf{Model} & \textbf{Coarse Acc.} & \textbf{Val. Acc.} & \textbf{Test Acc.} \\
\midrule
Swin (Satlas, frozen) + CNN/FC & 97.50\% & 75.00\% & -- \\
\textbf{Hierarchical ensemble} & \textbf{97.50\%} & \textbf{92.50\%} & \textbf{75.00\%} \\
\bottomrule
\end{tabular}
\end{adjustbox}
\end{table}

% \subsection{Comparative Study}
% \label{subsec:comparative_study}

% The four frameworks reflect different design choices for crop disease recognition. The Task~1 submissions explored complementary strategies for multimodal learning, ranging from biophysically informed ensemble fusion to deep representation learning and modality-specific classification. The results show that different combinations of spectral information, visual representations, and prediction fusion can yield competitive solutions to multimodal disease diagnosis.

% The Task~2 submission followed a different direction, focusing on hierarchical classification of Sentinel satellite imagery using pretrained transformer representations. Since the two tasks involve different data modalities and evaluation settings, their rankings should be interpreted separately rather than as a direct comparison of model performance.

\subsection{Leaderboard Results}

\begin{figure*}[!t]
    \centering
    \begin{minipage}[t]{0.48\textwidth}
        \centering
        \includegraphics[width=\linewidth]{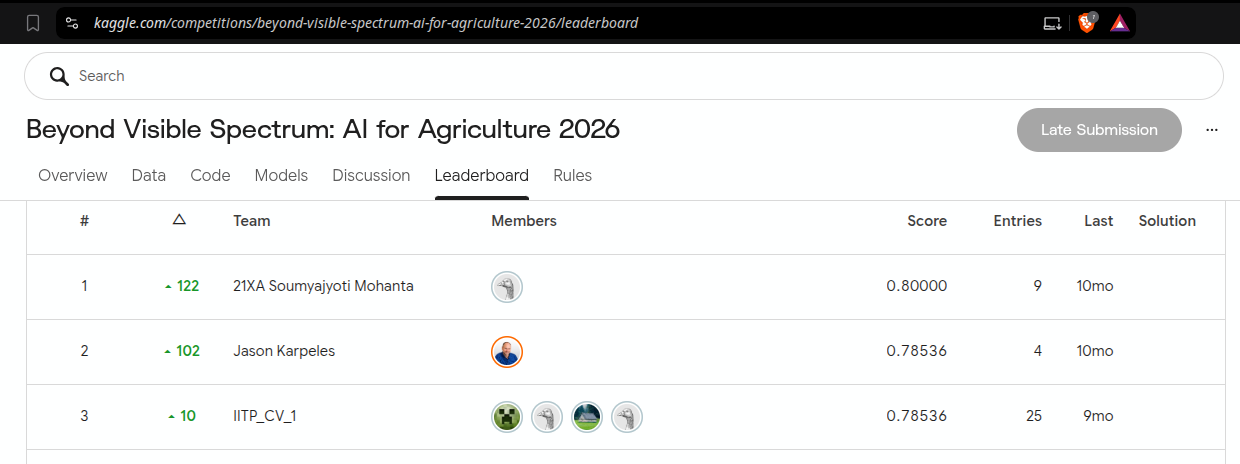}
        % \par\smallskip
        % {\small (a) \href{https://www.kaggle.com/competitions/beyond-visible-spectrum-ai-for-agriculture-2026/leaderboard}{Task~1 leaderboard}}
    \end{minipage}\hfill%
    \begin{minipage}[t]{0.48\textwidth}
        \centering
        \includegraphics[width=\linewidth]{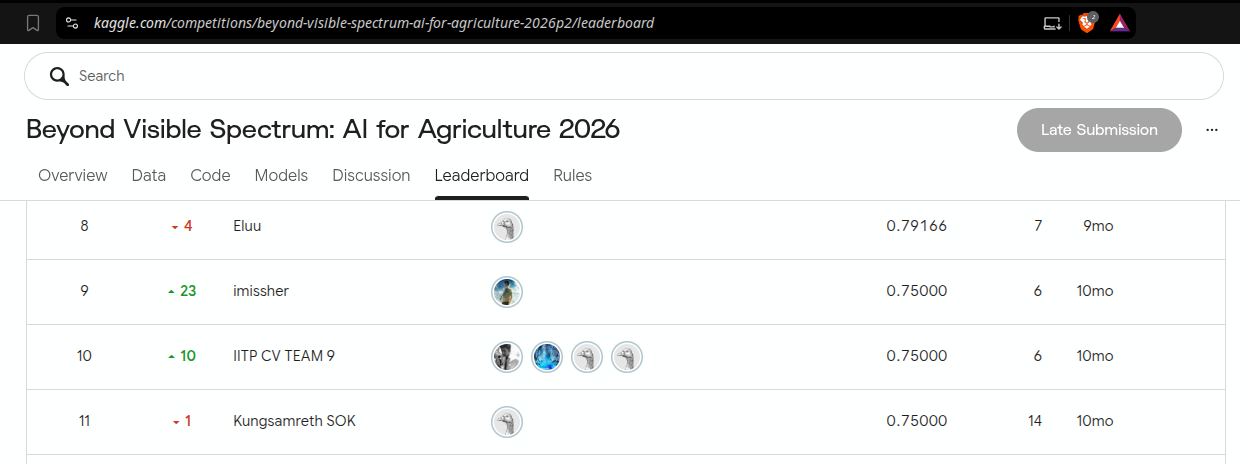}
        % \par\smallskip
        % {\small (b) \href{https://www.kaggle.com/competitions/beyond-visible-spectrum-ai-for-agriculture-2026p2/leaderboard}{Task~2 leaderboard}}
    \end{minipage}
    \caption{Competition leaderboards: (a) \href{https://www.kaggle.com/competitions/beyond-visible-spectrum-ai-for-agriculture-2026/leaderboard}{\textcolor{black}{Task~1 leaderboard}}; (b) \href{https://www.kaggle.com/competitions/beyond-visible-spectrum-ai-for-agriculture-2026p2/leaderboard}{\textcolor{black}{Task~2 leaderboard}}.}
    \label{fig:leaderboard}
\end{figure*}

Table~\ref{tab:ranks} summarizes the team names and final leaderboard positions for all three frameworks, and Figure~\ref{fig:leaderboard}(a,b) shows the corresponding Task~1 and Task~2 leaderboards.

\begin{table}[t]
\centering
\caption{Team names, final leaderboard positions, and scores for the
three frameworks.}
\label{tab:ranks}
\begin{adjustbox}{width=\linewidth}
\begin{tabular}{@{}lllll@{}}
\toprule
\textbf{Framework} & \textbf{Task} & \textbf{Team} &
\textbf{Rank} & \textbf{Score} \\
\midrule
Framework~1 & Task~1 & 21XA Soumyajyoti Mohanta & 1st  & 0.80000 \\
Framework~2 & Task~1 & IITP\_CV\_1               & 3rd  & 0.78536 \\
Framework~3 & Task~2 & IITP CV TEAM 9            & 10th & 0.75000 \\
\bottomrule
\end{tabular}
\end{adjustbox}
\end{table}

\section{Conclusion}
\label{sec:concl}

This report presented three complementary frameworks developed for the ``Beyond Visible Spectrum: AI for Agriculture 2026'' competition, comprising two solutions for Task~1 and one solution for Task~2. The approaches explored different strategies for agricultural disease recognition using multimodal UAV imagery and multispectral satellite data, highlighting the potential of spectral analysis, deep representation learning, ensemble methods, and hierarchical classification.

For Task~1, the two frameworks investigated complementary approaches to multimodal disease recognition. The first framework combined biophysically informed spectral feature engineering, Optimal Transport-based domain alignment, and temperature-calibrated ensemble fusion. The second integrated deep visual representations, spectral mixture-of-experts learning, and gradient-boosted classification through a hard-voting ensemble. Together, these approaches explored different strategies for leveraging complementary spectral and visual information.

For Task~2, the third framework employed a hierarchical classification approach based on a pretrained Swin-v2-Base feature extractor, a parent classifier, and specialized child classifiers to distinguish between closely related disease categories. This design explored hierarchical decision-making as a means of improving fine-grained classification from multispectral satellite imagery.

Overall, the three frameworks demonstrate complementary strategies for agricultural disease recognition across UAV-based multimodal imagery and satellite observations. Their methodological differences highlight the importance of modality-specific feature extraction, domain alignment, specialist learning, prediction calibration, and appropriate fusion strategies. Future work will investigate more effective cross-modal fusion, improved generalization across acquisition domains, and efficient adaptation of pretrained models to limited labeled agricultural data.

% \section*{Acknowledgment}
% The authors gratefully acknowledge the organizers of the \href{https://www.kaggle.com/competitions/beyond-visible-spectrum-ai-for-agriculture-2026/overview}{\textcolor{blue}{``Beyond Visible Spectrum: AI for Agriculture 2026''}} competition for organizing the challenge. The authors also acknowledge the partial computational support provided by the Aryabhatta Supercomputing Centre (ASC), IIT Patna, established under the National Supercomputing Mission (NSM), Government of India.

\section*{Acknowledgment}
The authors acknowledge partial computational support
provided by the Aryabhatta Supercomputing Center (ASC), IIT
Patna, for this work.

% The organizers of the \href{https://www.kaggle.com/competitions/beyond-visible-spectrum-ai-for-agriculture-2026/overview}{\textcolor{blue}{``Beyond Visible Spectrum: AI for Agriculture 2026''}} competition are gratefully acknowledged. The Aryabhatta Supercomputing Centre (ASC), IIT Patna, established under the National Supercomputing Mission (NSM), Government of India, is also gratefully acknowledged for providing partial computational support for this work.

\bibliographystyle{IEEEtran} 
\bibliography{custom}

\end{document}